%% file: main.tex
\documentclass[10pt]{article}

\usepackage[margin=0.88in]{geometry}
\usepackage{amsmath,amssymb,amsthm,mathtools}
\usepackage{booktabs}
\usepackage{array}
\usepackage{graphicx}
\usepackage{float}
\usepackage{microtype}
\usepackage{enumitem}
\usepackage[round,authoryear]{natbib}
\usepackage[hidelinks]{hyperref}
\usepackage{url}
\hypersetup{
  pdftitle={Separating Interception from Adaptation in Bayesian-Optimization Initialization Curves: An Exact Finite-Pool Baseline},
  pdfauthor={Changsu Jeong}
}

\input{generated_results.tex}

\newtheorem{proposition}{Proposition}[section]

\theoremstyle{remark}

\newcommand{\E}{\mathbb{E}}
\newcommand{\Var}{\operatorname{Var}}

\newcommand{\GPUCB}{\mbox{GP-UCB}}

\title{\textbf{Separating Interception from Adaptation in\\
Bayesian-Optimization Initialization Curves}\\
{\large An Exact Finite-Pool Baseline}}
\author{Changsu Jeong\\\small Independent Researcher}
\date{July 2026}

\begin{document}
\maketitle

\begin{abstract}
Recent finite-grid experiments show that the total number of evaluations
needed by Bayesian optimization (BO) can be U-shaped in the size of its random
initial batch.  Such a curve mixes two effects: the batch can directly contain
the target or points that a later search would query, and it can change the
fitted surrogate and hence the later path.  We derive an exact
order-preserving null that isolates the first effect.  For a pool of \(N\)
points, a unique target at rank \(r\) in an initial-batch-independent order,
and a uniform size-\(n\) batch charged in full, the post-batch number of
unselected predecessors is hypergeometric.  The resulting expected total cost
has constant nonnegative second difference
\(2(r-1)/[N(N-1)]\), so even a nonadaptive order can produce a U-shape.
However, the family is sharply constrained: its rank-equivalent diagnostic
must be constant across \(n\), and a curve whose first minimum is \(m\) can
fall by at most \(m(m+1)/N\) from its zero-batch cost.  Applied only to three
approximate aggregate values reported by \citet{cheon2026initial}, the implied
ranks are approximately \SourceRankOne{}, \SourceRankSixteen{}, and
\SourceRankThirtyFive{}, and the reported \(n=1\) to \(n=16\) decrease is
\SourceObservedDrop{} evaluations.  Taking the printed approximations as
point estimates, and throughout a declared nearest-display sensitivity
envelope, this exceeds a deletion-only depth ceiling of
approximately \SourceRobustDepthBound{}.  Under the null's sampling and cost
assumptions,
this supports failure of at least one null assumption, but does not identify
its cause.  We then pair frozen replay with refitted \GPUCB{} on
deterministic finite grids.  For the \(9\times9\) centered objective, the mean
total cost falls from \TwoDCenterActualZero{} at \(n=0\) to
\TwoDCenterActualFour{} at \(n=4\), whereas the exact frozen-order total cost
rises to approximately \TwoDCenterFrozenExactFour{}; the paired adaptive
residual is
\TwoDCenterResidualFour{} evaluations
(descriptive Monte Carlo \(95\%\) interval
\TwoDCenterResidualFourCI{}).
The result is a null model and diagnostic, not a universal initialization
rule or a replacement for mechanism-specific experiments.
\end{abstract}


\section{Introduction}

Bayesian optimization typically begins with an uninformed or space-filling
initial design, fits a probabilistic surrogate, and then selects later
evaluations with an acquisition function
\citep{jones1998efficient,frazier2018tutorial,garnett2023bayesian}.  The number
of initial evaluations matters because each one is paid up front, while too
few observations can leave the adaptive policy with a poorly informed model.
Common dimension-based heuristics were developed for computer experiments
\citep{loeppky2009choosing}, but they do not by themselves optimize the total
cost of the combined initial and adaptive phases.

\citet{cheon2026initial} make this tradeoff explicit.  Across several
finite-grid BO settings, they report a U-shaped total-cost curve in the
initial-batch size.  Their proposed mechanism is variance-driven boundary
exploration: with little initial coverage, one-step acquisition rules can
visit corners and faces before moving inward; a moderate random batch
shortcuts that itinerary.  They support the explanation with trajectories,
multiple acquisition functions and hyperparameter treatments, space-filling
  designs, and a two-step lookahead comparison.

A random batch, however, can shorten a later trajectory without changing that
trajectory's order.  It may contain the target, or it may contain points that
the later procedure would otherwise query.  We call this \emph{interception}.
It is a finite-population effect distinct from \emph{adaptation}, by which the
batch observations change the subsequent order.  Raw total-cost curves mix
the two.

This paper develops a deliberately narrow diagnostic:

\begin{quote}
What initialization curve would arise if the post-initialization order were
fixed independently of the random batch and initialization only deleted
already evaluated points?
\end{quote}

Our contributions are:

\begin{enumerate}[leftmargin=1.45em,itemsep=2pt,topsep=4pt]
  \item a specialization of a classical finite-population law into an exact
  deletion-only BO null with a probability mass function, mean, and variance;
  \item a discrete-convexity characterization, including the condition under
  which its mean initially decreases and a depth bound for any U-shape;
  \item a rank-equivalent consistency diagnostic: one fixed order, or an
  initial-size-independent mixture of orders, implies the same mean rank at
  every informative batch size;
  \item a conditional arithmetic application to three approximate numbers
  explicitly printed by \citet{cheon2026initial}, showing that direct
  interception alone cannot account for their reported decrease when the
  stated null assumptions and declared display-sensitivity envelope hold; and
  \item a paired finite-grid experiment that separates frozen replay from a
  \GPUCB{} path refitted on the identical initial batch.
\end{enumerate}

The conclusion is intentionally asymmetric.  Under uniform sampling without
replacement, full-batch charging, a uniquely recognized target, and an
initial-size-independent later order or rank mixture, failure means that at
least one of those assumptions does not describe the observed curve.  It does
not establish that boundary exploration, kernel learning, or any other
specific mechanism caused the failure.  Conversely, compatibility with the
null would not prove that a realized path stayed fixed.

\section{Related work and scope}

The BO literature supplies acquisition rules, regret analyses, and practical
implementations for sequential black-box optimization.  Our controlled
experiment uses \GPUCB, introduced and analyzed by
\citet{srinivas2010gpucb}, solely as a deterministic finite-pool policy.
Nothing here changes its regret theory.

Initial-design research asks how many points to use and which points they
should be.  \citet{bossek2020initial} compare initial-sample sizes and
sampling families for EGO on BBOB.  Direct studies of the size question also
include controlled comparisons by \citet{furuuchi2024initial}, the broad COCO
benchmark analysis of \citet{leriche2021coco}, and the
informed-initialization framework of \citet{hvarfner2025informed}.
\citet{kamrah2023diverse} show that diversity can help space exploration yet
slow hyperparameter learning, while \citet{ren2024optimal} optimize a batch
design through a terminal-variance criterion.  These works compare budgets
or design families; they do not derive a fixed-order interception law or pair
frozen replay with a refitted path.  Our null instead holds a complete later
order fixed and calculates how uniform deletion changes first-hit cost.

Boundary over-exploration is an established concern.  Cylindrical kernels
\citep{oh2018bock} and virtual derivative observations
\citep{siivola2017boundary} directly address boundary behavior; local trust
regions provide a broader response to global over-exploration and
high-dimensional modeling \citep{eriksson2019turbo}.  Nonmyopic acquisition
rules can also alter the value of exploratory actions
\citep{wu2019twostep,jiang2020nonmyopic}.  Our baseline neither competes with
nor validates these methods.  It poses a complementary identification
question: what remains after direct interception is removed?

Finite-population order statistics and sampling without replacement are
classical \citep{oneill2025order}; related waiting-time laws are often written
in negative-hypergeometric form \citep{schuster1987negative}, while our
conditional count of unselected predecessors is hypergeometric.  Fixed search
orders also arise in search-cost problems outside BO
\citep{damaschke2009ranking}.  Most closely, \citet{myatt2026decreasing}
prove that the expected minimum decreases discretely convexly as a
finite-population sample grows.  Our charged-batch first-hit cost instead
combines target inclusion with deletion from a fixed order; the depth and rank
diagnostics and paired BO application are different.  We claim no priority
for the underlying sampling laws.  In the bounded primary-literature search
for this paper, we did not find the full BO-specific synthesis or the paired
frozen-versus-refitted application below; this is not a categorical claim of
first discovery.

\section{An exact deletion-only null}

\subsection{Setup and cost convention}

Let \(x_1,\ldots,x_N\) be a fixed order over distinct candidates and let the
unique target be \(x_r\).  The order is fixed before, and independently of,
the random initial batch.  Draw \(S\) uniformly from the
\(\binom{N}{n}\) size-\(n\) subsets.  All \(n\) batch evaluations are charged,
even if \(x_r\in S\).  If the target is absent, replay the fixed order, skip
members of \(S\), and stop when \(x_r\) is evaluated.  Let \(T\) be total
cost.

This convention matches a parallel or precommitted batch.  Sequential
initialization with early stopping would be a different model.

\subsection{Distribution and moments}

\begin{proposition}[Exact interception law]\label{prop:law}
For \(n<N\), let \(P=N-1\), \(a=r-1\), \(d=P-n\), and
\(q=(N-n)/N\).  Conditional on \(x_r\notin S\), the number \(K\) of
unselected predecessors is
\[
K\sim\operatorname{Hypergeom}(P,a,d).
\]
Consequently,
\[
\Pr(T=n)=\frac nN
\]
and, for
\(k\in[\max\{0,d-(P-a)\},\min\{a,d\}]\),
\[
\Pr(T=n+1+k)
=q\frac{\binom ak\binom{P-a}{d-k}}{\binom Pd}.
\]
Moreover,
\begin{align}
C_r(n):=\E[T]
&=n+\frac{N-n}{N}
\left[1+(r-1)\frac{N-1-n}{N-1}\right],\label{eq:mean}\\
\Var(T)
&=q\sigma_K^2+q(1-q)(1+\mu_K)^2,\label{eq:variance}
\end{align}
where
\[
\mu_K=\frac{ad}{P},\qquad
\sigma_K^2=\frac{a(P-a)d(P-d)}{P^2(P-1)}
\]
for \(P>1\), with the degenerate boundaries interpreted directly.
\end{proposition}

\paragraph{Proof.}
The target is in \(S\) with probability \(n/N\).  Conditional on its absence,
the \(d=N-1-n\) unselected non-targets form a uniform subset of the other
\(P=N-1\) points, of which \(a=r-1\) precede the target.  This gives the
hypergeometric law and probability mass function.  Its standard first two
moments, followed by total expectation and total variance for the
target-present/absent mixture, give \eqref{eq:mean}--\eqref{eq:variance}.
\(\square\)

\subsection{Shape, minimizers, and a depth limit}

\begin{proposition}[Constant curvature]\label{prop:curvature}
For \(N>1\), \(M=N-1\), and \(a=r-1\),
\begin{align}
C_r(n+1)-C_r(n)
&=\frac{M^2-2a(M-n)}{NM},
\qquad 0\le n<N,\label{eq:firstdiff}\\
C_r(n+2)-2C_r(n+1)+C_r(n)
&=\frac{2a}{NM}\ge0,
\qquad 0\le n\le N-2.\label{eq:seconddiff}
\end{align}
Thus \(C_r\) is discretely convex.  Its first step is negative exactly when
\[
r>\frac{N+1}{2}.
\]
For \(a>0\), the real zero of the first difference is
\[
\theta=M-\frac{M^2}{2a}.
\]
On any admissible integer interval \([L,U]\subseteq[0,N]\), let
\[
j_{[L,U]}=\min\{U,\max\{L,\lceil\theta\rceil\}\}.
\]
If \(j_{[L,U]}<U\) and the forward difference there is zero,
\(j_{[L,U]}\) and \(j_{[L,U]}+1\) tie; otherwise \(j_{[L,U]}\) is the
unique minimizer on the interval.  For \(r=1\), the curve is increasing.
\end{proposition}

\paragraph{Proof.}
Substitution into \eqref{eq:mean} gives \eqref{eq:firstdiff}; differencing
again gives \eqref{eq:seconddiff}.  The remaining statements follow from the
sign change of an affine, nondecreasing first difference. \(\square\)

The proposition shows why U-shape alone is not a mechanism test.  A late
target gives enough opportunities for a random batch to remove fixed-path
predecessors that the mean can initially fall, even though the order does not
adapt.

The same family is nevertheless shallow when its minimum occurs early.

\begin{proposition}[Early-minimum depth bound]\label{prop:depth}
For \(N>1\), let \(M=N-1\), \(a=r-1\), and suppose the first minimizing
batch size of \(C_r\) is \(m\).  Then
\[
C_r(0)-C_r(m)\le \frac{m(m+1)}{N}.
\]
More generally, if the curve has reached its first minimum by \(b\), then its
maximum decrease from \(n=0\) is at most \(b(b+1)/N\).
\end{proposition}

\paragraph{Proof.}
Summing the first differences through \(m-1\) gives
\[
C_r(0)-C_r(m)
=\frac{m\{a(2M-m+1)-M^2\}}{NM}.
\]
If \(m\le M/2\), the requirement
\(C_r(m+1)-C_r(m)\ge0\) bounds
\(a\le M^2/[2(M-m)]\); substituting this bound into the sum gives
\(mM(m+1)/[2N(M-m)]\le m(m+1)/N\).
If \(m\ge M/2\), using only \(a\le M\) in the same sum gives
\(m(M-m+1)/N\le m(m+1)/N\).  The bound increases with \(m\), yielding the
second statement. \(\square\)

For \(N=1\), both admissible costs equal one and the zero-depth statement is
trivial.  The proposition also holds for any \(n\)-independent random-rank
mixture: its mean has the identical algebra with
\(a=\E[R]-1\in[0,M]\).

\subsection{Random ranks and a consistency diagnostic}

Suppose the fixed order itself is random, but its target rank \(R\) is
independent of \(S\) and its distribution does not change with \(n\).
Because \eqref{eq:mean} is affine in \(r\), the mixture mean depends only on
\(\bar r=\E[R]\).  For \(0\le n\le N-2\), invert the mean:
\begin{equation}
r_{\mathrm{eq}}(n)
=1+\frac{N-1}{N-1-n}
\left[\frac{N\{C(n)-n\}}{N-n}-1\right].
\label{eq:rank-equivalent}
\end{equation}
Every deterministic order recovers \(r\); every \(n\)-independent order
mixture recovers \(\E[R]\).  Therefore nonconstant
\(r_{\mathrm{eq}}(n)\) is incompatible with the null.  Constancy is only a
necessary diagnostic: distinct path-generating processes can share the same
mean curve.

\section{A paired frozen-versus-refitted diagnostic}

Let \(A\) be a deterministic sequential policy on a finite pool.  First run
\(A\) from a declared anchor state, independent of later random batches, to
obtain a reference path ending at the target.  For every sampled initial set
\(S\), compute:

\begin{enumerate}[leftmargin=1.45em,itemsep=2pt,topsep=4pt]
  \item \(T_{\mathrm{frozen}}(S)\): charge the batch, replay the reference
  order, and skip \(S\);
  \item \(T_A(S)\): charge the same batch, refit the policy on its observations,
  and run it to the target; and
  \item \(D(S)=T_A(S)-T_{\mathrm{frozen}}(S)\).
\end{enumerate}

The identity
\[
T_A(S)=T_{\mathrm{frozen}}(S)+D(S)
\]
is bookkeeping, not a causal decomposition under arbitrary interventions.
Its value comes from pairing: both arms receive the identical \(S\).
The exact null gives \(\E[T_{\mathrm{frozen}}]\); a paired standard error for
\(\bar D\) quantifies path-change evidence in the declared simulation.
Negative \(D\) means that refitting reaches the target sooner than frozen
replay; positive \(D\) means it is slower.

The reference path must not be fitted to the observed initialization curve,
selected separately for each \(n\), or built from the same sampled \(S\).
Any of those choices would make the null circular.

\section{Illustration using a published initialization curve}

\citet[Appendix A.1 and Figure 5]{cheon2026initial} report, for their oracle
three-dimensional experiment, a tested range \(n_0=1,\ldots,35\), an optimum
\(n_0^\star=16\), \(N=1331\), and approximately
\[
C(1)\approx94,\qquad C(16)\approx76.4,\qquad C(35)\approx81.
\]
These are printed approximations, not raw episode data.  The source supplies
neither a rounding rule nor uncertainty bounds for these three values.  We
therefore use the printed values first as point estimates, then declare a
nearest-display sensitivity envelope of \(\pm0.5,\pm0.05,\pm0.5\),
respectively.  This envelope is our convention, not a confidence interval or
source-supplied error bound.

Equation~\eqref{eq:rank-equivalent} gives
\[
r_{\mathrm{eq}}(1)\approx\SourceRankOne,\quad
r_{\mathrm{eq}}(16)\approx\SourceRankSixteen,\quad
r_{\mathrm{eq}}(35)\approx\SourceRankThirtyFive.
\]
The three rank-equivalent intervals remain disjoint throughout that declared
envelope.  Calibrating the deletion-only null to the \(n=1\) printed point
estimate gives
\[
C_{\mathrm{null}}(16)\approx\SourcePredSixteen,\qquad
C_{\mathrm{null}}(35)\approx\SourcePredThirtyFive.
\]
The corresponding reported values are \(76.4\) and \(81\).

The depth bound avoids calibrating a rank and makes the conditional
contradiction explicit.  Throughout the declared envelope,
\[
C(1)-C(16)\ge\SourceSensitivityDrop>0,\qquad
C(35)-C(16)\ge\SourceSensitivityUpturn>0.
\]
For a convex null mean, the second inequality forces a positive forward
difference by step 34, so its first minimum \(m\le34\).  The first inequality
forces \(C(0)>C(1)\), while minimality gives \(C(m)\le C(16)\).  Hence
\[
C(1)-C(16)<C(0)-C(m)
\le\frac{34\cdot35}{1331}
\approx\SourceRobustDepthBound,
\]
contradicting the envelope's lower drop
\(\SourceSensitivityDrop\).  If one additionally uses the reported
\(n_0^\star=16\), the tighter ceiling is
approximately \(\SourceExactDepthBound\).

Thus, taking the printed approximations as point estimates and throughout our
declared envelope, no single \(n\)-independent deletion-only rank mixture can
reproduce them under the null's uniform-sampling, full-batch-cost, and target
assumptions.  At least one null assumption must fail.  This is consistent with
the source paper's adaptive-path explanation, but does \emph{not} distinguish
boundary exploration from other path-changing mechanisms.  Episode-level
data were not supplied with the arXiv manuscript and were not used here.

\section{Controlled \GPUCB{} experiment}

\subsection{Design}

We use five deterministic unit-height Gaussian-bump objectives:
one-dimensional center and boundary optima on a 41-point grid, and
two-dimensional center, edge-midpoint, and corner optima on a \(9\times9\)
grid.  Objective width is matched within dimension: \(0.18\) in one
dimension and \(0.24\) in two.  Each objective has a unique finite-grid
maximizer.  The surrogate is a zero-mean, unit-variance RBF Gaussian process
with the same within-dimension lengthscales and \(10^{-9}\) numerical jitter.
At every step,
\[
x_t=\arg\max_{x\ \mathrm{unobserved}}
\left\{\mu_{t-1}(x)+\sqrt{2}\,\sigma_{t-1}(x)\right\},
\]
with the smallest lexicographic index selected among acquisition values
within absolute and relative tolerance \(10^{-12}\) of the maximum.  The
target is used only to stop a run.

The no-observation \GPUCB{} trajectory is computed once per scenario before
sampling any batch.  Batch sizes are \(n\in\{0,2,4,8,12,16\}\).
For each of \ExperimentReplicates{} deterministic seeds, one PCG64
permutation is drawn; its prefixes make the batches nested across \(n\).
Frozen and refitted arms share the same batch.  We report means, paired
standard errors, normal \(95\%\) intervals for descriptive Monte Carlo
uncertainty, the actual-path intersection count and rate against the complete
fixed reference set, and the Jaccard overlap of actual and frozen post-batch
sets.  Direct target hits are excluded from the first two overlap means.  The
experiment is not a benchmark: hyperparameters are fixed, objectives are
noiseless, and only \GPUCB{} is tested.

\subsection{Results}

\begin{figure}[H]
  \centering
  \includegraphics[width=\linewidth]{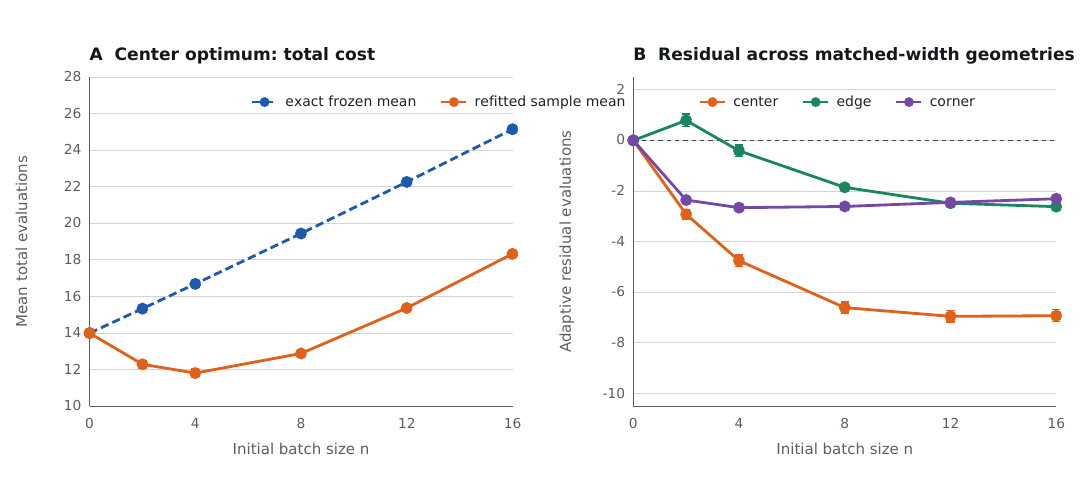}
  \caption{\textbf{Frozen replay and adaptive path change.}
  Left: exact frozen mean and refitted sample-mean total cost on the
  \(9\times9\) centered objective.  The deletion-only null rises while
  refitted \GPUCB{} first falls and then rises.
  Right: paired adaptive residual
  \(T_{\mathrm{GP-UCB}}-T_{\mathrm{frozen}}\) for three matched-width
  two-dimensional geometries; negative values are beneficial adaptation.
  Error bars are descriptive normal 95\% Monte Carlo intervals over matched
  batches.}
  \label{fig:experiment}
\end{figure}

\begin{table}[H]
\centering
\caption{Selected \(9\times9\) Monte Carlo sample means.  Costs include the
complete initial batch.  Each displayed row obeys
\(\overline T_{\rm actual}-\overline T_{\rm frozen}=\overline D\) before
rounding; negative residual is beneficial adaptation.}
\label{tab:selected}
\small
\begin{tabular}{llrrrr}
\toprule
Optimum & \(n\) & frozen total & actual total & residual & residual SE\\
\midrule
Center & 0 & \TwoDCenterFrozenZero & \TwoDCenterActualZero
  & \TwoDCenterResidualZero & \TwoDCenterResidualZeroSE\\
Center & 2 & \TwoDCenterFrozenTwo & \TwoDCenterActualTwo
  & \TwoDCenterResidualTwo & \TwoDCenterResidualTwoSE\\
Center & 4 & \TwoDCenterFrozenFour & \TwoDCenterActualFour
  & \TwoDCenterResidualFour & \TwoDCenterResidualFourSE\\
Center & 8 & \TwoDCenterFrozenEight & \TwoDCenterActualEight
  & \TwoDCenterResidualEight & \TwoDCenterResidualEightSE\\
Edge & 4 & \TwoDEdgeFrozenFour & \TwoDEdgeActualFour
  & \TwoDEdgeResidualFour & \TwoDEdgeResidualFourSE\\
Corner & 4 & \TwoDCornerFrozenFour & \TwoDCornerActualFour
  & \TwoDCornerResidualFour & \TwoDCornerResidualFourSE\\
\bottomrule
\end{tabular}
\end{table}

Figure~\ref{fig:experiment} exhibits the separation sought by the design.
For the centered objective, the fixed reference path reaches the target at
rank \TwoDCenterReferenceRank.  Its exact frozen total cost rises from
\TwoDCenterFrozenExactZero{} at \(n=0\) to
approximately \TwoDCenterFrozenExactFour{} at \(n=4\).  Refitted \GPUCB{}
instead falls from
\TwoDCenterActualZero{} to \TwoDCenterActualFour{}.  At \(n=4\), the paired
sample means are frozen \TwoDCenterFrozenFour{}, actual
\TwoDCenterActualFour{}, and adaptive residual
\TwoDCenterResidualFour{} evaluations with standard error
\TwoDCenterResidualFourSE.  Interception alone therefore has the wrong
direction for the left arm in this controlled case.

The path metrics agree that refitting changes more than cost.  Among the
\TwoDCenterOverlapEligibleFour{} center runs without a direct initial target
hit at \(n=4\), the actual post-batch path contains on average
\TwoDCenterReferenceOverlapCountFour{} points from the complete fixed
reference, or \TwoDCenterReferenceOverlapRateFour{} of its own length.  Its
mean post-path Jaccard overlap with frozen replay is
\TwoDCenterPostPathJaccardFour{}.

Residuals differ across the three matched-width geometries.  At \(n=4\), the
centered, edge-midpoint, and corner residuals are
\TwoDCenterResidualFour, \TwoDEdgeResidualFour, and
\TwoDCornerResidualFour, respectively.  This descriptive association does
not isolate a general location effect: only one objective family, grid
resolution, kernel family, within-dimension lengthscale, and acquisition rule
are represented.

The implementation checks frozen replay against an independent formula.
Across all experiment cells, the largest Monte Carlo deviation between mean
frozen post-cost and its exact hypergeometric expectation is
\MaxFrozenMCError.  The reported maximum algebraic decomposition error is
\MaxDecompositionError{} because the residual is defined pairwise as actual
minus frozen; this is an arithmetic identity check, not independent
validation.  Normal and optimized Python runs reproduce byte-identical result
files.

\section{Discussion and limitations}

\paragraph{What the null can establish.}
An observed U-shape is not sufficient evidence of adaptation because the
deletion-only family can itself be U-shaped.  A large depth, inconsistent
rank equivalents, or a nonzero paired residual can reject that restricted
family when its uniform-sampling, full-batch-cost, target, and
initial-size-independent-order assumptions apply.  Rejection means that at
least one assumption fails; a paired frozen/refitted experiment is needed to
attribute the remaining cost difference to refitting within its declared
design.

\paragraph{What it cannot establish.}
Null rejection does not identify why the path changes.  Boundary exploration,
posterior-mean changes, hyperparameter learning, acquisition optimization,
and numerical tie-breaking can all contribute.  Direct trajectory metrics
and mechanism-specific interventions remain necessary.

\paragraph{Finite and unique targets.}
The theory assumes a finite pool, uniform sampling without replacement, one
exactly recognized target, full-batch charging, and noiseless skipping.
Continuous simple regret, multiple acceptable targets, noisy success, LHS or
Sobol designs, and early-stopped initialization require different laws.

\paragraph{Reference-order choice.}
BO from no observations is not defined uniformly across acquisition
functions.  \GPUCB{} admits the declared prior-and-tie-break anchor; EI and PI
generally require an incumbent, and Thompson sampling requires coupled
randomness.  A broader comparison must predeclare acquisition-specific
anchors and common random numbers rather than reuse our path mechanically.

\paragraph{Published-number illustration.}
The source-paper calculation uses three printed approximations.  Our declared
nearest-display envelope is a sensitivity analysis, not a source-supplied
error model.  The conditional gap is large throughout that envelope, but the
calculation supplies neither episode-level uncertainty nor a replacement for
reproducing the authors' experiment.

\section{Conclusion}

Initialization curves conflate direct interception with policy adaptation.
Specializing a classical finite-population law gives the interception
component a restrictive constant-curvature mean.  It can generate a U-shape,
so shape alone is not a mechanism test; yet its depth and rank-consistency
restrictions make its assumptions testable.  Pairing frozen replay with a
refitted policy then measures the remaining path change without changing the
initial batch.  Under explicitly checked assumptions, this complementary
baseline turns a qualitative initialization curve into a sharper question:
how much did the initial batch merely pre-evaluate, and how much did it
redirect the search?

\appendix

\section{Reproducibility summary}

The public source package contains the exact theory implementation,
exhaustive small-\(N\) verifier, \GPUCB{} simulator, unit tests, checked
aggregate outputs, figure generator, source-number diagnostic, configuration,
and seed range.  It requires Python 3.11 or newer, NumPy, and ReportLab for
figure regeneration; the exact theory and source diagnostic use only the
standard library.  The checked byte-reference environment is Python 3.12.13,
NumPy 2.3.5, and ReportLab 4.4.9.  The arXiv ZIP is built from an explicit
allowlist and is tested after extraction in an isolated directory.  The
ancillary instructions distinguish repository, extracted-package-root, and
extracted-\texttt{anc/} commands.  The ancillary result verifier reports
hashes for checked generated outputs; hashes of the separately distributed
manuscript PDF and release ZIP are kept in release records outside the source
archive.

\bibliographystyle{plainnat}
\begingroup
\footnotesize
\setlength{\bibsep}{0pt}
\linespread{0.9}\selectfont
\raggedright
\bibliography{references}
\endgroup

\end{document}

%% file: generated_results.tex
\newcommand{\SourceRankOne}{93.14}
\newcommand{\SourceRankSixteen}{61.87}
\newcommand{\SourceRankThirtyFive}{48.49}
\newcommand{\SourcePredSixteen}{106.92}
\newcommand{\SourcePredThirtyFive}{123.33}
\newcommand{\SourceObservedDrop}{17.6}
\newcommand{\SourceSensitivityDrop}{17.05}
\newcommand{\SourceSensitivityUpturn}{4.05}
\newcommand{\SourceExactDepthBound}{0.204}
\newcommand{\SourceRobustDepthBound}{0.894}
\newcommand{\ExperimentReplicates}{1,024}
\newcommand{\TwoDCenterReferenceRank}{14}
\newcommand{\TwoDCenterFrozenZero}{14.000}
\newcommand{\TwoDCenterFrozenExactZero}{14.000}
\newcommand{\TwoDCenterActualZero}{14.000}
\newcommand{\TwoDCenterResidualZero}{0.000}
\newcommand{\TwoDCenterResidualZeroSE}{0.000}
\newcommand{\TwoDCenterFrozenTwo}{15.214}

\newcommand{\TwoDCenterActualTwo}{12.295}
\newcommand{\TwoDCenterResidualTwo}{-2.919}
\newcommand{\TwoDCenterResidualTwoSE}{0.096}
\newcommand{\TwoDCenterFrozenFour}{16.566}
\newcommand{\TwoDCenterFrozenExactFour}{16.691}
\newcommand{\TwoDCenterActualFour}{11.813}
\newcommand{\TwoDCenterResidualFour}{-4.753}
\newcommand{\TwoDCenterResidualFourSE}{0.115}
\newcommand{\TwoDCenterFrozenEight}{19.490}

\newcommand{\TwoDCenterActualEight}{12.886}
\newcommand{\TwoDCenterResidualEight}{-6.604}
\newcommand{\TwoDCenterResidualEightSE}{0.111}
\newcommand{\TwoDEdgeFrozenFour}{10.412}

\newcommand{\TwoDEdgeActualFour}{10.000}
\newcommand{\TwoDEdgeResidualFour}{-0.412}
\newcommand{\TwoDEdgeResidualFourSE}{0.116}
\newcommand{\TwoDCornerFrozenFour}{8.579}

\newcommand{\TwoDCornerActualFour}{5.922}
\newcommand{\TwoDCornerResidualFour}{-2.657}
\newcommand{\TwoDCornerResidualFourSE}{0.050}
\newcommand{\TwoDCenterResidualFourCI}{[-4.978, -4.528]}
\newcommand{\TwoDCenterReferenceOverlapCountFour}{3.332}
\newcommand{\TwoDCenterReferenceOverlapRateFour}{0.457}
\newcommand{\TwoDCenterPostPathJaccardFour}{0.229}
\newcommand{\TwoDCenterOverlapEligibleFour}{964}
\newcommand{\MaxFrozenMCError}{0.124}
\newcommand{\MaxDecompositionError}{0}

%% file: main.bbl
\begin{thebibliography}{21}
\providecommand{\natexlab}[1]{#1}
\providecommand{\url}[1]{\texttt{#1}}
\expandafter\ifx\csname urlstyle\endcsname\relax
  \providecommand{\doi}[1]{doi: #1}\else
  \providecommand{\doi}{doi: \begingroup \urlstyle{rm}\Url}\fi

\bibitem[Bossek et~al.(2020)Bossek, Doerr, and Kerschke]{bossek2020initial}
Jakob Bossek, Carola Doerr, and Pascal Kerschke.
\newblock Initial design strategies and their effects on sequential model-based
  optimization: An exploratory case study based on {BBOB}.
\newblock In \emph{Proceedings of the Genetic and Evolutionary Computation
  Conference}, pages 778--786. Association for Computing Machinery, 2020.
\newblock \doi{10.1145/3377930.3390155}.

\bibitem[Cheon et~al.(2026)Cheon, Odgers, Koh, and Tsay]{cheon2026initial}
Mujin Cheon, James Odgers, Dong-Yeun Koh, and Calvin Tsay.
\newblock How many initial points does {B}ayesian optimization need?
\newblock \emph{arXiv preprint arXiv:2607.04356}, 2026.
\newblock URL \url{https://arxiv.org/abs/2607.04356}.

\bibitem[Damaschke(2009)]{damaschke2009ranking}
Peter Damaschke.
\newblock Ranking hypotheses to minimize the search cost in probabilistic
  inference models.
\newblock \emph{Discrete Applied Mathematics}, 157\penalty0 (6):\penalty0
  1218--1228, 2009.
\newblock \doi{10.1016/j.dam.2007.12.006}.

\bibitem[Eriksson et~al.(2019)Eriksson, Pearce, Gardner, Turner, and
  Poloczek]{eriksson2019turbo}
David Eriksson, Michael Pearce, Jacob Gardner, Ryan~D. Turner, and Matthias
  Poloczek.
\newblock Scalable global optimization via local {B}ayesian optimization.
\newblock In \emph{Advances in Neural Information Processing Systems},
  volume~32, 2019.
\newblock URL \url{https://arxiv.org/abs/1910.01739}.

\bibitem[Frazier(2018)]{frazier2018tutorial}
Peter~I. Frazier.
\newblock A tutorial on {B}ayesian optimization.
\newblock \emph{arXiv preprint arXiv:1807.02811}, 2018.
\newblock URL \url{https://arxiv.org/abs/1807.02811}.

\bibitem[Furuuchi and Yamada(2024)]{furuuchi2024initial}
Shunya Furuuchi and Shu Yamada.
\newblock Verifying the effect of initial sample size in {B}ayesian
  optimization.
\newblock \emph{Total Quality Science}, 10\penalty0 (1):\penalty0 8--19, 2024.
\newblock \doi{10.17929/tqs.10.8}.

\bibitem[Garnett(2023)]{garnett2023bayesian}
Roman Garnett.
\newblock \emph{Bayesian Optimization}.
\newblock Cambridge University Press, 2023.
\newblock \doi{10.1017/9781108348973}.

\bibitem[Hvarfner et~al.(2025)Hvarfner, Eriksson, Bakshy, and
  Balandat]{hvarfner2025informed}
Carl Hvarfner, David Eriksson, Eytan Bakshy, and Maximilian Balandat.
\newblock Informed initialization for {B}ayesian optimization and active
  learning.
\newblock In \emph{Advances in Neural Information Processing Systems},
  volume~38, pages 68425--68452. Curran Associates, Inc., 2025.
\newblock URL
  \url{https://proceedings.neurips.cc/paper_files/paper/2025/hash/62dda5f9daae593009bfef839e02c891-Abstract-Conference.html}.

\bibitem[Jiang et~al.(2020)Jiang, Jiang, Balandat, Karrer, Gardner, and
  Garnett]{jiang2020nonmyopic}
Shali Jiang, Daniel Jiang, Maximilian Balandat, Brian Karrer, Jacob Gardner,
  and Roman Garnett.
\newblock Efficient nonmyopic {B}ayesian optimization via one-shot multi-step
  trees.
\newblock In \emph{Advances in Neural Information Processing Systems},
  volume~33, pages 18039--18049, 2020.
\newblock URL
  \url{https://proceedings.neurips.cc/paper/2020/hash/d1d5923fc822531bbfd9d87d4760914b-Abstract.html}.

\bibitem[Jones et~al.(1998)Jones, Schonlau, and Welch]{jones1998efficient}
Donald~R. Jones, Matthias Schonlau, and William~J. Welch.
\newblock Efficient global optimization of expensive black-box functions.
\newblock \emph{Journal of Global Optimization}, 13:\penalty0 455--492, 1998.
\newblock \doi{10.1023/A:1008306431147}.

\bibitem[Kamrah et~al.(2023)Kamrah, Ghoreishi, Ding, Chan, and
  Fuge]{kamrah2023diverse}
Eesh Kamrah, Seyede~Fatemeh Ghoreishi, Zijian Ding, Joel Chan, and Mark Fuge.
\newblock How diverse initial samples help and hurt {B}ayesian optimizers.
\newblock \emph{Journal of Mechanical Design}, 145\penalty0 (11):\penalty0
  111703, 2023.
\newblock \doi{10.1115/1.4063006}.

\bibitem[Le~Riche and Picheny(2021)]{leriche2021coco}
Rodolphe Le~Riche and Victor Picheny.
\newblock Revisiting {B}ayesian optimization in the light of the {COCO}
  benchmark.
\newblock \emph{Structural and Multidisciplinary Optimization}, 64\penalty0
  (5):\penalty0 3063--3087, 2021.
\newblock \doi{10.1007/s00158-021-02977-1}.

\bibitem[Loeppky et~al.(2009)Loeppky, Sacks, and Welch]{loeppky2009choosing}
Jason~L. Loeppky, Jerome Sacks, and William~J. Welch.
\newblock Choosing the sample size of a computer experiment: A practical guide.
\newblock \emph{Technometrics}, 51\penalty0 (4):\penalty0 366--376, 2009.
\newblock \doi{10.1198/TECH.2009.08040}.

\bibitem[Myatt and Ronayne(2026)]{myatt2026decreasing}
David~P. Myatt and David Ronayne.
\newblock Decreasing returns to sampling without replacement.
\newblock \emph{Economics Letters}, 264:\penalty0 112956, 2026.
\newblock \doi{10.1016/j.econlet.2026.112956}.

\bibitem[Oh et~al.(2018)Oh, Gavves, and Welling]{oh2018bock}
ChangYong Oh, Efstratios Gavves, and Max Welling.
\newblock {BOCK}: {B}ayesian optimization with cylindrical kernels.
\newblock In \emph{Proceedings of the 35th International Conference on Machine
  Learning}, pages 3868--3877, 2018.
\newblock URL \url{https://proceedings.mlr.press/v80/oh18a.html}.

\bibitem[O'Neill(2025)]{oneill2025order}
B.~O'Neill.
\newblock The distribution of order statistics under sampling without
  replacement.
\newblock \emph{Journal of Statistical Theory and Applications}, 24\penalty0
  (3):\penalty0 663--698, 2025.
\newblock \doi{10.1007/s44199-025-00125-y}.

\bibitem[Ren and Sweet(2024)]{ren2024optimal}
Jiuge Ren and David Sweet.
\newblock Optimal initialization of batch {B}ayesian optimization.
\newblock \emph{arXiv preprint arXiv:2404.17997}, 2024.
\newblock URL \url{https://arxiv.org/abs/2404.17997}.

\bibitem[Schuster and Sype(1987)]{schuster1987negative}
Eugene~F. Schuster and William~R. Sype.
\newblock On the negative hypergeometric distribution.
\newblock \emph{International Journal of Mathematical Education in Science and
  Technology}, 18\penalty0 (3):\penalty0 453--459, 1987.
\newblock \doi{10.1080/0020739870180316}.

\bibitem[Siivola et~al.(2017)Siivola, Vehtari, Vanhatalo, Gonz{\'a}lez, and
  Andersen]{siivola2017boundary}
Eero Siivola, Aki Vehtari, Jarno Vanhatalo, Javier Gonz{\'a}lez, and
  Michael~Riis Andersen.
\newblock Correcting boundary over-exploration deficiencies in {B}ayesian
  optimization with virtual derivative sign observations.
\newblock \emph{arXiv preprint arXiv:1704.00963}, 2017.
\newblock URL \url{https://arxiv.org/abs/1704.00963}.

\bibitem[Srinivas et~al.(2010)Srinivas, Krause, Kakade, and
  Seeger]{srinivas2010gpucb}
Niranjan Srinivas, Andreas Krause, Sham~M. Kakade, and Matthias Seeger.
\newblock Gaussian process optimization in the bandit setting: No regret and
  experimental design.
\newblock In \emph{Proceedings of the 27th International Conference on Machine
  Learning}, pages 1015--1022, 2010.
\newblock URL \url{https://arxiv.org/abs/0912.3995}.

\bibitem[Wu and Frazier(2019)]{wu2019twostep}
Jian Wu and Peter~I. Frazier.
\newblock Practical two-step lookahead {B}ayesian optimization.
\newblock In \emph{Advances in Neural Information Processing Systems},
  volume~32, 2019.
\newblock URL
  \url{https://proceedings.neurips.cc/paper_files/paper/2019/hash/2e6d9c6052e99fcdfa61d9b9da273ca2-Abstract.html}.

\end{thebibliography}
